\pdfoutput=1
\documentclass[10pt,twocolumn,letterpaper]{article}
\usepackage[pagenumbers]{iccv}  
\usepackage{graphicx,amsmath,amssymb,amsthm,mathtools,booktabs,microtype,xcolor,bm}
\definecolor{iccvblue}{rgb}{0.21,0.49,0.74}
\usepackage[pagebackref,breaklinks,colorlinks,allcolors=iccvblue]{hyperref}
\def\paperID{****}
\def\confName{ICCV}
\def\confYear{2027}

\usepackage{enumitem}
\setlist[enumerate]{leftmargin=*,itemsep=1pt,topsep=2pt,parsep=0pt}
\AtBeginDocument{\setlength\abovedisplayskip{4pt plus 2pt}\setlength\belowdisplayskip{4pt plus 2pt}\setlength\abovedisplayshortskip{2pt plus 2pt}\setlength\belowdisplayshortskip{3pt plus 2pt}}
\theoremstyle{definition}
\newtheorem{theorem}{Theorem}\newtheorem{proposition}{Proposition}\newtheorem{lemma}{Lemma}
\newtheorem{aproposition}{Proposition}[section]
\theoremstyle{remark}
\newcommand{\Hr}{\hat H}
\newcommand{\E}{\mathbb{E}}
\renewcommand{\Re}{\operatorname{Re}}
\newcommand{\Et}{E_{\mathrm{temp}}}
\newcommand{\corrHF}{\mathrm{corr}_{\mathrm{HF}}}
\newcommand{\dTV}{d_{\mathrm{TV}}}
\newcommand{\para}[1]{\noindent\textbf{#1}\enspace}
\newcommand{\OOSTEXT}{over 144 cells (two velocities, three transports, three weights, eight bands) the median relative error of the
kept incoherent energy \eqref{eq:V} is 41\% for the i.i.d.\ model, 3.0\% for AR(1), 2.8\% for AR(2) and 0.8\% for the empirical
autocovariance (lags $\le30$), and that of the temporal error \eqref{eq:Etime} 43\%, 5.8\%, 1.7\% and 0.6\%; the in-sample errors are
nearly the same, so these are predictions, not fits.}
\newcommand{\OOSMORE}{Statistics transferred from one velocity to the other predict less well (median 14--24\%): the generator's temporal
statistics depend on the motion.}
\newcommand{\INDEPTEXT}{The evaluation flow does not change any conclusion: under RAFT or DIS flow on the ground truth every comparison
keeps its sign and nearly its size (limited BFECC vs.\ bilinear: $-0.0055$ vs.\ $-0.0061$ LPIPS, 20/20 scenes either way), and DISTS
agrees with LPIPS. Filtering as such makes the video markedly more truthful in time ($\Et$ 7.13 grey levels without filtering, 6.02
at $a=0.4$).}
\newcommand{\INDEPMORE}{Limited MacCormack, second order on smooth data, gains no LPIPS on real video but has the smallest PSNR cost;
limited Lanczos-4 has the largest LPIPS gain and PSNR cost, and the limiter changes it little. An exploratory adaptive BFECC keeps
BFECC's LPIPS gain on our pipeline with a smaller PSNR and $\Et$ cost but gains less LPIPS on Real-ESRGAN. Choosing the best transport
per scene improves on the best fixed transport for each metric by almost nothing (LPIPS $-0.0090$ vs.\ $-0.0089$ for limited Lanczos;
PSNR $-0.036$ vs.\ $-0.037$\,dB for MacCormack), because the scenes agree on the ranking. Together with the benefit test this is why we
stop at a choice of transport and weight rather than build an adaptive controller.}

\title{Stably Wrong: Temporal Filtering Stabilises Hallucination\\in Generative Video Super-Resolution}
\author{Guofu Tang\qquad Jiaxing Lai\\
The Hong Kong University of Science and Technology (Guangzhou)\\
{\tt\small \{gtang794, jlai822\}@connect.hkust-gz.edu.cn}}

\begin{document}
\maketitle

\begin{abstract}
Generative super-resolution synthesises convincing fine texture, but applied frame by frame to video it flickers. A common,
training-free remedy is a flow-guided recursive filter that warps the previous output and blends it with the new frame, and its
success is judged by frame-difference metrics, which implicitly equate temporal stability with faithful restoration. We question this
assumption and show that the filtered video is often \emph{stably wrong}: beyond the input's resolution limit, the generated texture
is largely unrelated to the true texture, and the filter averages away the part that flickers while keeping the part that persists.
Unlike prior work, which designs alignment modules or treats stabilisation as purely beneficial, we provide a diagnostic framework for
this setting: a per-band measure of how much generated texture is true and how persistent the rest is, a motion-compensated Fourier
model that separates interpolation dissipation from correlated averaging, a sharper transport used as a controlled probe, and a lower
bound that locates where no filter that sees only the video can separate true texture from stable hallucination.
\end{abstract}

\section{Introduction}\label{sec:intro}
\begin{figure}[t]\centering
\includegraphics[width=\linewidth]{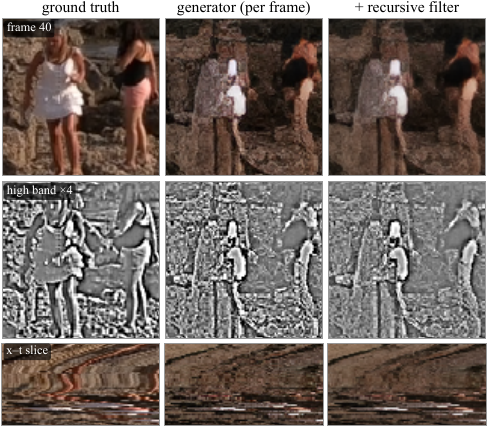}
\caption{Stably wrong. The per-frame generator (official Real-ESRGAN, scene 120, mild degradation) paints rock-like texture onto the
people; the recursive filter removes the flicker and keeps that texture (bottom: the crop's centre row over 50 frames, time downwards;
straighter streaks are more stable). Above 0.25 cycles/pixel this generator reproduces only 3--5\% of the true texture while putting
0.8--1.5 times the true energy there.}\label{fig:teaser}
\end{figure}

Generative super-resolution (SR) no longer returns the smooth average of all plausible answers; it synthesises sharp, natural texture
that the low-resolution input does not contain. In video this strength becomes a weakness: a generator applied frame by frame invents
its texture slightly differently in every frame, and the result flickers. Video SR networks address this with built-in propagation such as recurrent alignment or temporal attention. A
cheaper family keeps any per-frame generator and stabilises its output afterwards with a flow-guided recursive filter, which warps the
previous output along the estimated motion and blends it with the new frame. The same recursion drives temporal anti-aliasing,
motion-compensated denoising and blind temporal consistency, and it needs no training. Its effect is usually judged by how little
consecutive frames differ after motion compensation, and by that standard it works well.

What these metrics do not ask is whether the stabilised texture is the right texture. Analyses of alignment in VSR measure how much
detail a single warp loses and design modules that lose less, and the trade-off between perceptual quality and fidelity has been
characterised for still images. What happens to generated texture when it is warped and blended again and again, how much of what
survives is true, and whether a better filter could keep only the true part, has not been studied. We ran into these questions with a
strong restore--generate--stabilise pipeline: at mild degradation it outperformed a diffusion VSR model with a temporal adapter on
fidelity, perceptual quality and stability, yet its output looked smooth, and when we replaced the warp by a sharper one to keep more
texture, the perceptual scores improved while agreement with the ground truth fell.

\begin{figure*}[t]\centering
\includegraphics[width=\linewidth]{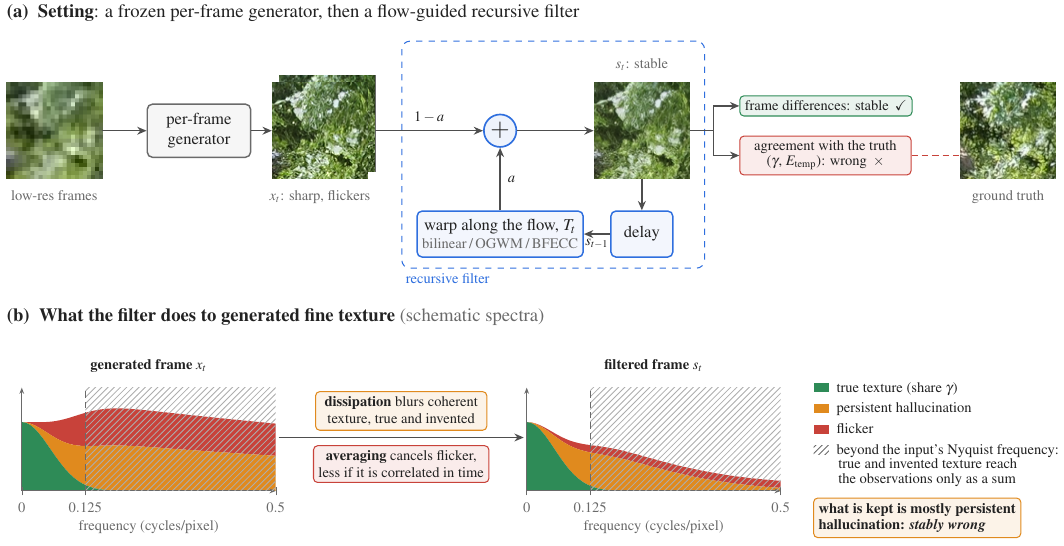}
\caption{Overview. (a)~A frozen per-frame generator followed by a flow-guided recursive filter, which blends each generated frame with
the previous output warped along the flow. The output is stable, which frame-difference metrics reward, while agreement with the
ground truth does not improve (thumbnails: scene 192, official Real-ESRGAN, bilinear warp, $a=0.4$). (b)~Schematic spectra: beyond the
input's Nyquist frequency the generated texture is mostly persistent hallucination and flicker; dissipation blurs coherent texture,
averaging cancels flicker, and what is kept is mostly persistent hallucination, which no observation-only filter can separate from the
true texture.}\label{fig:pipeline}
\end{figure*}

Our answer is that the stabilised video is \emph{stably wrong} (Fig.~\ref{fig:teaser}). Beyond the resolution limit of the input, the
generator's texture is mostly invented. Part of it changes from frame to frame and part of it moves consistently with the scene; the
filter cancels the first and carries the second forward. The result is stable, the temporal metrics reward it, and it is no closer to
the truth. Two mechanisms explain how the filter removes texture: \emph{dissipation}, by which every re-interpolation blurs texture that
moves with the scene, true and invented alike, so that a sharper warp keeps more of both; and \emph{averaging}, by which blending cancels
texture that changes from frame to frame---much less of it than the usual independent-noise model predicts, because generated texture is
correlated in time. Where every frame's degradation has erased the texture, true texture and persistent hallucination reach the
observations only as a sum, so no filter that sees only the video can keep one and drop the other. Figure~\ref{fig:pipeline}
summarises the setting and these findings. Rather than proposing another alignment module, we contribute a way to measure, explain and
bound this behaviour:
\begin{itemize}\setlength\itemsep{0pt}\setlength\topsep{2pt}
\item \emph{Stable hallucination, measured.} A per-band measure of how much of the true texture a generator reproduces and how persistent
  the rest is, on 420 real clips from three generators: the filter, not the generator, makes the hallucination stable.
\item \emph{A diagnostic model of the filter.} A motion-compensated Fourier analysis that separates dissipation from correlated averaging,
  predicts the energy the filter keeps on a real generator out of sample, and tells when filtering helps fidelity.
\item \emph{A controlled probe.} A sharper transport from fluid simulation tests that keeping more texture keeps more hallucination, in
  pre-registered experiments on 60 unseen scenes and under an independent flow estimator.
\item \emph{A limit.} A two-point lower bound that locates the band where observation-only control must fail.
\end{itemize}
Along the way we find that OpenCV's cubic and Lanczos-4 warps do not converge under repeated warping, and that DGAF-VSR's
upsampled-grid warp trades blur for misregistration. The algebra of every proposition is machine-checked in Lean~4.

\section{Related work}\label{sec:related}
\para{Generative SR and hallucination.} Adversarial SR~\cite{ledig2017srgan,wang2018esrgan,wang2021realesrgan} and diffusion
SR~\cite{wang2024stablesr,lin2024diffbir} trade pixel fidelity for perceptual quality by synthesising texture the input does not
determine; Blau and Michaeli~\cite{blau2018perception} showed that the trade-off is unavoidable, so some hallucination is the price of
realism rather than a defect of one model. Perceptual metrics such as LPIPS~\cite{zhang2018lpips} and DISTS~\cite{ding2020dists} reward
plausible texture whether or not it is the true one. What is missing for video is a measurement of how much generated texture is true,
per frequency band, and how it behaves over time; we provide one.

\para{Temporal consistency in VSR.} Video SR networks propagate through
time~\cite{sajjadi2018frvsr,chan2021basicvsr,chan2022basicvsrpp,chan2022realbasicvsr,liang2024vrt,chu2020tecogan}, and diffusion VSR
adds temporal layers or flow-guided latent propagation~\cite{zhou2024upscaleavideo,yang2024mgld,xie2025star,xu2025dgaf}; a second line
enforces consistency after a per-frame model~\cite{bonneel2015blind,lai2018learning,lei2020dvp}, as TAA does in
rendering~\cite{yang2020taasurvey}. Analyses of alignment measure the high-frequency loss of a \emph{single} warp: Xu
\etal~\cite{xu2023implicit} call bilinear resampling a low-pass filter, and DGAF-VSR~\cite{xu2025dgaf} warps on a $4\times$ grid to
lose less. They treat lost detail as lost signal. In a recursion the warp is applied at every frame, its errors compound into a steady
state, and the preserved detail is partly invented, so keeping more of it is not necessarily better.

\para{Recursive reprojection, advection and interpolation.} Yang \etal~\cite{yang2009amortized} derived the blur of bilinear
reprojection in exponentially smoothed rendering; texture advection preserves spectra or
variance~\cite{neyret2003advected,yu2011lagrangian,heitz2018histogram}; semi-Lagrangian solvers reduce numerical dissipation with BFECC
and limited MacCormack~\cite{kim2005flowfixer,selle2008maccormack,staniforth1991semi}; interpolation kernels and their moments are
classical~\cite{keys1981cubic,thevenaz2000interpolation}. There the transported quantity is the signal itself, so a more accurate
transport is simply better. In generative VSR it is partly invented, which turns accuracy into a question about what is preserved. We
extend Yang's blur to all frequencies and the spatio-temporal response and use BFECC as a controlled way to keep more texture.

\para{Measuring temporal quality.} The warp error between a frame and the motion-compensated previous frame, tOF and
tLPIPS~\cite{chu2020tecogan} are computed with DIS or RAFT flow~\cite{kroeger2016dis,teed2020raft}. The warp error compares the output
with itself and rewards any video that repeats its content, true or not; tLPIPS compares changes with ground-truth changes only in a
feature space. We separate stability, truthfulness and fidelity, and evaluate with a ground-truth-relative temporal error and an
independent flow estimator, so that a filter is not rewarded for agreeing with its own flow.

\section{Setting and the phenomenon}\label{sec:phenomenon}
\subsection{Setting and a motivating paradox}\label{sec:setting}\label{sec:story}
A frozen generator maps each low-resolution frame to a high-resolution frame $x_t$. The flow-guided recursive filter outputs
\begin{equation}\label{eq:rec}
  s_t = (1-m_t)\, x_t + m_t\, T_t(s_{t-1}),
\end{equation}
where $T_t$ moves the previous output along the estimated flow (the \emph{transport}, e.g.\ a bilinear warp) and $m_t=a$ outside
detected occlusions ($0$ inside). Texture is \emph{coherent} if it moves with the scene and \emph{incoherent} (flicker) if it changes
from frame to frame. We call a video \emph{stable} if consecutive frames agree after motion compensation (low warp error),
\emph{truthful} if their difference matches the ground truth's (low $\Et$, Sec.~\ref{sec:exp-indep}), and \emph{faithful} if each frame
agrees with the ground truth (PSNR, and $\corrHF$, the correlation with the ground-truth high band).

This study started from a paradox. A restore--generate--stabilise pipeline we built, a Real-ESRGAN-type generator fed by a multi-frame
restorer and stabilised by \eqref{eq:rec}, outperformed STAR~\cite{xie2025star} with a temporal adapter at mild degradation in
pre-registered tests on REDS~\cite{nah2019reds}, by 0.96\,dB PSNR with 17\% lower LPIPS and 29\% lower warp error; yet its output looked
smooth (details in App.~\ref{app:ids}). It serves below as the third of three generators.

\subsection{How much generated texture is true, and how much persists}\label{sec:gamma}
We take every generator and degradation level of our main validation (60 REDS scenes never used for training, Sec.~\ref{sec:exp}),
i.e.\ 420 clips, and look at the output before any post-hoc filter. Per radial frequency band we regress the output $x$ on the ground
truth $g$ (luma, Tukey window):
\begin{equation}\label{eq:gamma}
  \gamma = \frac{\Re\langle g,\,x\rangle}{\|g\|^2}, \qquad \kappa = \frac{\|x\|^2}{\|g\|^2}.
\end{equation}
If the output is $\gamma g$ plus texture unrelated to $g$, the regression returns exactly that $\gamma$: $\gamma=1$ means the true
texture is fully reproduced, $\gamma=0$ that none of it is, and $\kappa$ is the energy the generator puts in the band relative to the
truth. The persistence $\pi$ is the frame-to-frame correlation of the unrelated part $x-\gamma g$ along the true motion (DIS flow on
the ground truth, forward--backward check), divided by the same correlation of the true texture, so that the blur of the warp affects
both alike.

\begin{table}[t]\centering\small\setlength\tabcolsep{3pt}
\resizebox{\linewidth}{!}{\begin{tabular}{llcccccc}\toprule
& & \multicolumn{2}{c}{$\gamma$ (median)} & & & \multicolumn{2}{c}{persistence $\pi$}\\\cmidrule(lr){3-4}\cmidrule(lr){7-8}
gen. & level & $.15$--$.2$ & $.45$--$.5$ & $\gamma<0.5$ & $\kappa$ & mid & high\\\midrule
R-ESRGAN & mild & 0.26 & 0.02 & 58/60 & 0.75 & 0.46 & 0.21\\
R-ESRGAN & hard & 0.12 & 0.00 & 60/60 & 0.65 & 0.36 & 0.14\\
R-ESRGAN ft & mild & 0.22 & 0.01 & 60/60 & 0.53 & 0.44 & 0.22\\
R-ESRGAN ft & hard & 0.10 & 0.01 & 60/60 & 0.45 & 0.32 & 0.11\\
\midrule
ours, filtered$^\dagger$ & mild & 0.24 & 0.02 & 60/60 & 0.47 & 0.84 & 0.69\\
ours, filtered$^\dagger$ & hard & 0.16 & 0.01 & 60/60 & 0.41 & 0.81 & 0.61\\
ours, filtered$^\dagger$ & unseen & 0.06 & 0.00 & 60/60 & 0.33 & 0.69 & 0.40\\
\bottomrule\end{tabular}}
\caption{Generated fine texture is almost unrelated to the truth, and only part of it persists. Main-validation scenes (60 per row),
output before any post-hoc filter. $\gamma$: share of the true texture the output reproduces per radial band (cycles/pixel; the
$4\times$ input's Nyquist frequency is 0.125); $\gamma<0.5$: scenes where this holds in every band above 0.15; $\kappa$: the output's
energy relative to the truth's at 0.15--0.2; $\pi$: frame-to-frame correlation of the part of the output unrelated to the truth,
along the true motion, relative to that of the true texture (mid 0.125--0.25, high 0.25--0.5). R-ESRGAN: official weights; ft:
fine-tuned on our degradations; $^\dagger$our pipeline, whose fusion step already contains a recursive filter ($a=0.5$).}\label{tab:gamma}
\end{table}

Table~\ref{tab:gamma} shows that the generated texture is wrong everywhere: above 0.15 cycles/pixel, beyond the $4\times$ input's
Nyquist frequency of 0.125, $\gamma<0.5$ in every band in 418 of 420 clips, and the median falls to 0.00--0.02 at 0.45--0.5, although
the generators put 33--75\% of the true energy into the band at 0.15--0.2. It is only partly stable: along the true motion, the
unrelated texture of the two per-frame generators (upper rows) is 32--46\% as persistent as real texture at 0.125--0.25 and 11--22\%
above 0.25. Our pipeline (lower rows), whose fusion step already applies a recursive filter with $a=0.5$, reaches 69--84\% and
40--69\% while its $\gamma$ is as small as before. The filter therefore averages away the part of the hallucination that changes and
keeps the part that persists: ``stably wrong'' describes the filtered video, not the generator. (The comparison is not paired, since
our pipeline also differs in generator and input.)

\section{Why: dissipation, averaging and a limit}\label{sec:theory}
\para{Model.} We analyse one spatial frequency $\omega$ on a periodic grid under uniform translation by $\delta$ pixels per frame. An
interpolator with taps $w_k(\delta)$ has the response $H_\delta(\omega)=\sum_k w_k(\delta)\,e^{-i\omega k}$; relative to the exact shift,
$\Hr(\omega) = H_\delta(\omega)\,e^{i\omega\delta} = q\,e^{i\phi}$, so that $q<1$ means dissipation, $q>1$ amplification and
$\phi\neq0$ dispersion (a frequency-dependent position error). In coordinates that move with the scene, \eqref{eq:rec} becomes, per
frequency,
\begin{equation}\label{eq:freqrec}
  S_t = x\,S_{t-1} + (1-a)\,X_t, \qquad x = a\Hr .
\end{equation}

\subsection{Where coherent texture goes: dissipation}
One two-tap warp already blurs texture that moves with the scene.
\begin{lemma}[two-tap transports]\label{lem:twotap}
For weights $(1-\ell,\ \ell)$, $|H|^2 = 1 - 4\ell(1-\ell)\sin^2(\omega/2)$. Bilinear interpolation has $\ell=\delta$.
\end{lemma}
Every bilinear warp by a fractional shift thus loses amplitude at every non-zero frequency, most at half-pixel shifts. Longer kernels
blur less but can move content by the wrong amount: a transport moves content by the first moment of its taps.
\begin{proposition}[moments and consistency]\label{prop:moments}
Let $M_0=\sum_k w_k$ and $M_1=\sum_k k\,w_k$. A transport moves content by $M_1$ pixels per step, so it is consistent only if $M_0=1$ and
$M_1=\delta$.
\begin{enumerate}
\item For the Keys cubic kernel with parameter $A$ (OpenCV uses $A=-0.75$),
  \begin{equation}\label{eq:keysbias}
    M_1-\delta = -(2A+1)\,\delta(1-\delta)(1-2\delta),
  \end{equation}
  which vanishes for every $\delta$ only if $A=-0.5$ (Catmull--Rom).
\item At a fixed physical displacement $D$ and a fixed CFL number $c$ (displacement per step in grid cells), a defect $e=M_1-\delta$
  per step accumulates to the drift $De/c$, independent of the grid size: the scheme has order of accuracy zero.
\end{enumerate}
\end{proposition}
OpenCV's cubic warp therefore shifts content slightly wrongly at every step, and refining the grid does not remove the drift; the
minimal moment correction and the cubic kernel's amplification are in Prop.~\ref{prop:momentsB}, and Fig.~\ref{fig:transport}
(App.~\ref{app:transports}) shows the blur and the drift on a real texture.

The filter applies the warp at every frame, so the blur compounds into a steady state.
\begin{proposition}[recursive and joint response]\label{prop:steady}
Starting from $S_0=X_0$ with an exactly translating input, the response after $t$ steps is $(1-a)\sum_{k<t}x^k+x^t$. For $|x|<1$ it
converges to
\begin{equation}\label{eq:R}
  R = \frac{1-a}{1-a\Hr} = \frac{1}{1+\kappa_a(1-\Hr)}, \qquad \kappa_a=\frac{a}{1-a},
\end{equation}
with $|R|^2 = (1-a)^2/(1-2aq\cos\phi+a^2q^2)$. A temporal component $e^{i\nu t}$ of the input passes with the joint response
$G(\omega,\nu) = (1-a)/(1-a\Hr(\omega)\,e^{-i\nu})$, and $R = G(\cdot,0)$. For bilinear transport and $|\omega|\le1$,
\begin{equation}
  \Bigl|\Re(1-\Hr)-\tfrac{\delta(1-\delta)}{2}\,\omega^2\Bigr| \le \tfrac{5}{96}\,\delta(1-\delta)\,\omega^4
\end{equation}
and $|\operatorname{Im}\Hr| = O(|\omega|^3)$, so to second order $R$ is a Gaussian blur of variance $\kappa_a\,\delta(1-\delta)$, the
interpolation term of~\cite{yang2009amortized}. Even pure dispersion ($q=1$, $\phi\neq0$) loses coherent energy in steady state.
\end{proposition}
A stronger filter therefore blurs more, and a position error alone also costs texture once it is repeated. A transport that blurs less
keeps more coherent texture. \emph{BFECC} warps forward, warps the result back, measures the round-trip error and compensates half of
it before warping forward again; a min--max limiter keeps the result within the range of the source neighbourhood (Algorithm~1). It
turns the first-order amplitude loss of bilinear interpolation into a second-order one without adding dispersion
(Prop.~\ref{prop:bfecc}). DGAF-VSR's upsampled-grid warp (\emph{OGWM}) is a two-tap interpolator that blurs less than bilinear but
misplaces content by up to 0.375\,px (Prop.~\ref{prop:ogwm}). \textbf{In short,} a better transport keeps more coherent
texture---whether it is true or not.

\subsection{Where flicker goes: averaging}
\begin{proposition}[incoherent averaging with correlated texture]\label{prop:incoh}
Let $x_t=c_t+n_t$, where $c_t$ translates exactly and $n_t$ is zero-mean and stationary with autocovariance $C(d)=\E[n_t\,\overline{n_{t-d}}]$,
and let $\nu_t$ be the incoherent part of the output. Then
\begin{equation}\label{eq:V}
  \E|\nu_t|^2 = \frac{(1-a)^2}{1-|x|^2}\Bigl[\,C(0)+2\Re\sum_{d\ge1}C(d)\,\bar x^{\,d}\Bigr].
\end{equation}
For AR(1) texture with coefficient $\rho$ and exact transport,
\begin{align}
  \frac{\E|\nu_t|^2}{C(0)} &= \frac{1-a}{1+a}\cdot\frac{1+a\rho}{1-a\rho}, \label{eq:ar1}\\
  \frac{\operatorname{Var}(\nu_t-\nu_{t-1})}{\operatorname{Var}(n_t-n_{t-1})} &= \frac{(1-a)^2}{(1+a)(1-a\rho)}. \label{eq:ar1f}
\end{align}
\end{proposition}
With $\rho=0$ these are the familiar i.i.d.\ values; positive correlation leaves more behind ($2.85$ times the i.i.d.\ value for $a=0.8$,
$\rho=0.6$). The energy removed from incoherent texture \emph{is} the flicker removed, so restoring it (e.g.\ by variance
re-scaling~\cite{heitz2018histogram}) restores the flicker. \textbf{In short,} texture that persists over several frames survives
averaging---which is how part of the hallucination becomes stable.

\subsection{When filtering helps fidelity}
Split the coherent part into true texture and the generator's persistent part, $x_t=g+b+n_t$, and write $b=(\gamma-1)g+b_\perp$ with
$b_\perp\perp g$, so that the coherent output is $\gamma g+b_\perp$: the $\gamma$ of \eqref{eq:gamma}, and $b_\perp$ the coherent
hallucination. The steady output is $R(g+b)+\nu_t$, so
\begin{align}
  s_t-g &= \underbrace{(R-1)\,g+R\,b}_{\text{static}} + \nu_t, \label{eq:err}\\
  (s_t-g)-(s_{t-1}-g) &= \nu_t-\nu_{t-1}. \label{eq:errdiff}
\end{align}
Persistent errors therefore affect fidelity but not the ground-truth-relative temporal error, whose energy, with $V=\E|\nu_t|^2$, is
\begin{equation}\label{eq:Etime}
  \Et = 2V - 2\Re\Bigl(xV + (1-a)^2\textstyle\sum_{j\ge0}\bar x^{\,j}\,C(j+1)\Bigr).
\end{equation}
\begin{proposition}[local benefit criterion]\label{prop:benefit}
If $\nu_t$ has zero mean, $\E|s_t-g|^2 = |(R-1)\,g+R\,b|^2 + \E|\nu_t|^2$, against $|b|^2+C(0)$ without filtering.
\begin{enumerate}
\item With exact transport, filtering never increases this error.
\item Consider a single frequency with real transport amplitude $h\le1$ acting on the coherent texture, AR(1) random texture with
  variance $\sigma^2$ and lag-one correlation $\rho$ whose kept energy follows \eqref{eq:ar1}, and let
  \begin{equation}\label{eq:benefit}
    \Lambda = (1-h)\,\bigl(\gamma(\gamma-1)\,|g|^2+|b_\perp|^2\bigr) + (1-\rho)\,\sigma^2 .
  \end{equation}
  If $\Lambda>0$, every sufficiently small weight $a>0$ lowers the error; if $\Lambda<0$, every sufficiently small weight raises it. The
  bracket equals $\Re\langle b,\,g+b\rangle$, and $\Lambda<0$ requires $0<\gamma<1$. (If the transport also attenuated the random
  texture by $h$, the last term would read $(1-h\rho)\,\sigma^2$.)
\end{enumerate}
\end{proposition}
Averaging always buys fidelity through $(1-\rho)\sigma^2$; dissipation removes true and invented coherent texture alike. Where the
coherent texture is mostly hallucination ($\gamma$ small, $b_\perp$ large), dissipation removes more error than truth and acts as a
\emph{hallucination filter}: in scene 120 (Fig.~\ref{fig:teaser}), $\gamma\le0.05$ above 0.25 cycles/pixel, so the bracket is positive
unless the coherent hallucination there carries less than 5\% of the true energy. This is why a transport that keeps more texture can
lower fidelity. The criterion is local: with $g=b=1$, $h=0.5$ and no random texture, $\Lambda>0$, yet the error $(2R(a)-1)^2$
vanishes at $a=2/3$ and grows again.

\subsection{What no filter can do}
Could a smarter filter keep the true texture and drop the invented one? The next bound is Le Cam's two-point argument of minimax
theory~\cite{tsybakov2009nonparametric}; its content is \emph{where} it applies.
\begin{theorem}[indistinguishable scenes]\label{thm:limit}
Let the observations---the low-resolution frames and anything computed from them, such as the generator's output---take values in a
finite set, as quantised frames do, with law $P$ under the scene $g$ and $Q$ under $g+u$, and let a controller output $y$ as any
function of the observations. Then
\begin{equation}\label{eq:limit}
  \max(\E_P\|y-g\|^2,\E_Q\|y-g-u\|^2)\ge\tfrac14\|u\|^2(1-\dTV)
\end{equation}
with $\dTV=\frac12\sum|P-Q|$ the total variation distance. In particular, if every frame is $L_t=D_t\,g$ with linear degradations
$D_t$ and $D_t\,u=0$ for all $t$, the two scenes give identical observations and the bound is $\frac14\|u\|^2$.
\end{theorem}
A Gaussian or bicubic anti-aliasing blur never makes $D_t\,u$ exactly zero, which is why the noisy form matters: with independent
Gaussian noise of standard deviation $\sigma$ per pixel before quantisation and $\varepsilon^2=\sum_t\|D_t\,u\|^2$, the standard Gaussian
bound $\dTV\le\varepsilon/(\sigma\sqrt{2\pi})$~\cite{tsybakov2009nonparametric} gives $\frac14\|u\|^2(1-0.4\,\varepsilon/\sigma)$.
\textbf{In short,} in the band every frame erases or attenuates far below the noise---for $\times4$ VSR, the band the anti-aliasing blur
removes, where Table~\ref{tab:gamma} finds the hallucination---true texture and stable hallucination enter the observations only through
their sum, so the right amount of filtering there cannot be read from the video. The bound is worst-case; we do not compute $\dTV$ for
our degradations.

\section{Experiments}\label{sec:exp}
\para{Protocol.} Controlled experiments test the theory exactly on 400 frames of a real generator. Two validations test its
consequences on real video; their plans, verdict scripts, code and checkpoints were hashed before any frame existed, so they are
pre-registered. The measurement of Sec.~\ref{sec:gamma}, the benefit test, the independent-flow evaluation and the DGAF-VSR comparison
were designed after the data existed and are diagnostic. App.~\ref{app:ids} lists every experiment with its status and code identifier.
\para{Data.} Pilot validation: all 30 REDS val scenes, 16 frames, three synthetic degradations (mild, hard, unseen). Main validation: 60
REDS \emph{train} scenes never used for training (every third of 021--198), 50 frames, centre $640\times336$, three degradations and
three generators (our pipeline, a Real-ESRGAN fine-tuned on our degradations, and the official Real-ESRGAN, which never saw them). The
warp error is the mean absolute difference, in grey levels (0--255), between a frame and the motion-compensated previous frame on
non-occluded pixels. Transports are compared at \emph{equal warp error}: each clip's frontier over $a$ is interpolated and averaged over
the overlapping range, so that a transport cannot win by filtering more strongly.

\begin{figure*}[t]\centering
\includegraphics[width=\linewidth]{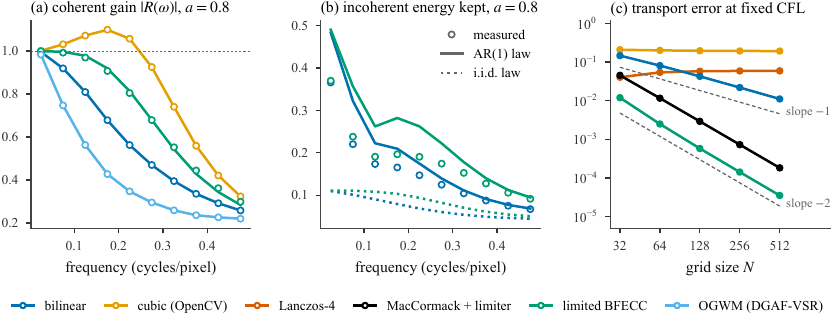}
\caption{The closed forms hold on 400 frames of official Real-ESRGAN output. (a)~Coherent gain, closed form (lines) and measured
(markers). (b)~Incoherent energy kept by the recursion: the AR(1) law fits, the i.i.d.\ law does not ($a=0.8$, the hardest case).
(c)~Transport error at fixed CFL: bilinear is first order, limited BFECC and MacCormack second order, OpenCV cubic and Lanczos-4 do not
converge.}\label{fig:theory}
\end{figure*}

\subsection{Do the closed forms hold on a real generator?}\label{sec:exp-theory}
We translate a REDS4 region by sub-pixel velocities for 400 frames, degrade every frame (MATLAB bicubic), regenerate it with the official
Real-ESRGAN, and measure in scene-aligned Fourier coordinates with periodic boundaries.
\para{Steady state (pre-registered).} The measured coherent gain matches \eqref{eq:R} to $4\times10^{-4}$ for bilinear, cubic, Lanczos and
OGWM, and the transient to $10^{-8}$ (Fig.~\ref{fig:theory}a). Two predictions failed: limited cubic BFECC deviates from
Prop.~\ref{prop:bfecc} by 0.093 (bilinear BFECC: 0.020) because the limiter clips cubic overshoot, and DIS flow did not add the predicted
dissipation. Generated texture is strongly correlated in time (lag-one correlation 0.23--0.83).
\para{Correlated averaging (pre-registered, then out of sample).} The AR(1) law beats the i.i.d.\ law in all 144 pre-registered cells and
lowers the median relative error of the kept incoherent energy from 40.3\% to 3.5\% (Fig.~\ref{fig:theory}b). Fitting the statistics on
frames 100--199 and predicting frames 200--399, \OOSTEXT
\para{Transport convergence.} At fixed CFL, bilinear converges at order 0.98, limited BFECC at 2.01 and limited MacCormack at 2.00, while
OpenCV's cubic and Lanczos-4 do not converge (Fig.~\ref{fig:theory}c); float64 reference kernels reproduce this exactly, and the
first-moment defect explains it (Eq.~\eqref{eq:keysbias} gives 0.029\,px at $\delta=0.375$; measured: 0.029). The energy budget in
App.~\ref{app:supp} (Fig.~\ref{fig:budget}) shows where the texture goes at $a=0.8$: bilinear loses coherent texture to transport,
limited BFECC keeps it, and OGWM keeps the least coherent texture and the most flicker.

\subsection{When does filtering help fidelity?}\label{sec:exp-benefit}
On the same sequences the closed form of Prop.~\ref{prop:benefit} predicts the error to the truth within 0.7\% for every weight. Luma PSNR
is 24.24\,dB without filtering and 25.12\,dB with the best single weight ($a=0.8$). A per-frequency weight chosen with knowledge of $g$
and $b$ reaches 26.00\,dB, 0.9\,dB above the best single weight, while the same rule computed from the observations alone (assuming $b=0$)
gives 25.10\,dB, no better than the best single weight (Fig.~\ref{fig:phase} in App.~\ref{app:supp}). The generator's stable texture
reproduces little of the truth at high frequencies ($\gamma=0.02$--$0.34$), so the ideal weight is large there (0.9--0.95) and small at
low frequencies (0--0.5): filtering helps fidelity most where the hallucination is, which is exactly the band where
Theorem~\ref{thm:limit} says the ideal weight cannot be estimated.

\subsection{Does keeping more texture keep more truth?}\label{sec:exp-val}
\begin{figure*}[t]\centering
\includegraphics[width=\linewidth]{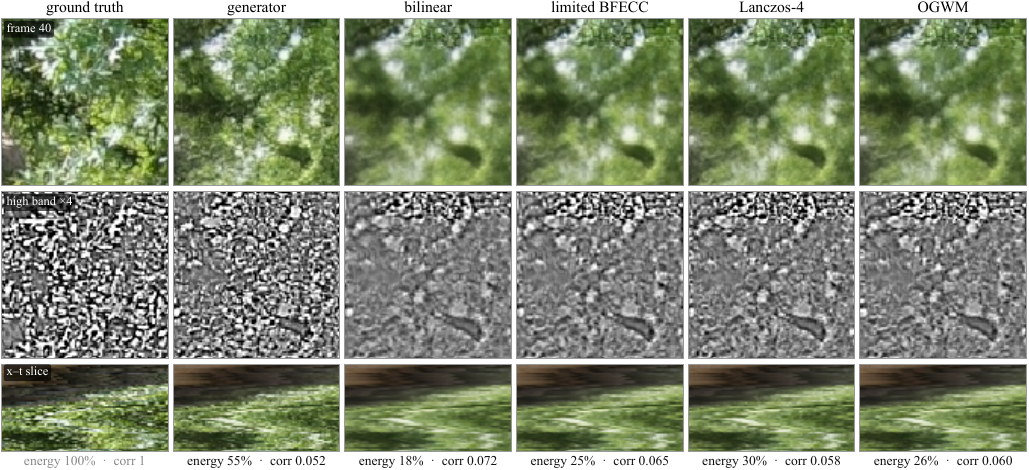}
\caption{Sharper transports keep more of the generator's texture, and that texture is not the truth's. Main-validation scene 192
(hard degradation, our pipeline, $a=0.8$; the largest LPIPS gain of BFECC over bilinear): crop of frame 40, its high band
($\sigma=1.5$, $\times4$), and the crop's centre row over 50 frames (time downwards). Below: high-band energy relative to the ground
truth, and correlation with the ground-truth high band. A typical scene is in App.~\ref{app:supp}.}\label{fig:qual}
\end{figure*}

Limited BFECC serves here as a probe: rather than a standalone restoration method, it is a principled way to keep more coherent texture
than bilinear at the same warp error. The theory predicts better perceptual scores and, because much of the kept texture is
hallucinated, lower fidelity. All five pre-registered hypotheses of the main validation held in almost every scene (Table~\ref{tab:val}),
including the two predicted costs: the probe lowers PSNR by 0.05--0.07\,dB and lowers $\corrHF$. The pilot validation (30 scenes, two
generators) passed in the same way (all cells Holm-$p\le0.021$). Figure~\ref{fig:qual} shows the scene with the largest LPIPS gain: the
sharper transports visibly keep more of the generator's high band than bilinear (25--30\% of the true high-band energy instead of
18\%), while its correlation with the true high band falls from 0.072 to 0.058--0.065. What they keep is the generator's texture.

\begin{table}[t]\centering\small\setlength{\tabcolsep}{3pt}
\resizebox{\linewidth}{!}{\begin{tabular}{llcccc}\toprule
Hypothesis & generator, level & wins & Holm $p$ & mean [95\% CI] & $d_z$\\\midrule
H1 LPIPS$\downarrow$ & ours, mild & 60/60 & $10^{-17}$ & .0087 [.0080,.0093] & 3.3\\
 & ours, hard & 59/60 & $10^{-16}$ & .0073 [.0066,.0079] & 2.7\\
 & ours, unseen & 60/60 & $10^{-17}$ & .0055 [.0050,.0058] & 3.5\\
H2 PSNR cost & ours, all levels & 59--60/60 & $10^{-16}$ & .055--.068\,dB & 2.0--3.1\\
H3 $\corrHF$ lower & ours, all levels & 59--60/60 & $10^{-16}$ & .0045--.0050 & 2.9--3.5\\
H4 LPIPS$\downarrow$ & fine-tuned R-ESRGAN & 57--58/60 & $10^{-14}$ & .0060--.0075 & 2.6--3.4\\
H5 LPIPS$\downarrow$ & official R-ESRGAN & 58/60 & $10^{-15}$ & .0052--.0058 & 2.4--2.8\\\bottomrule
\end{tabular}}
\caption{The probe gains LPIPS and loses fidelity in nearly every scene, as predicted. Main validation (pre-registered, 60 new scenes):
limited BFECC vs.\ bilinear at equal warp error. ``Wins'': scenes with the predicted sign (threshold $\ge37/60$); Holm $p$: exact
one-sided sign test, Holm-corrected over 13 cells; mean: paired difference with bootstrap interval; $d_z$: mean over the standard
deviation of the paired differences. H2 and H3 are predicted \emph{costs}.}\label{tab:val}
\end{table}

\begin{figure*}[t]\centering
\includegraphics[width=\linewidth]{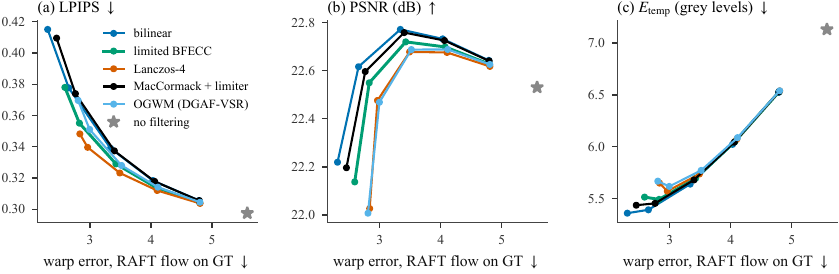}
\caption{Under an independent flow, transports that keep more texture lower LPIPS and cost PSNR and temporal truthfulness; no filtering
(star) is worst on $\Et$. 20 main-validation scenes, hard, our pipeline: LPIPS, PSNR and $\Et$ against the warp error under RAFT flow on
the ground truth, $a\in\{0.2,0.4,0.6,0.8,0.9\}$ (right to left).}\label{fig:frontier}
\end{figure*}

\subsection{Is the result an artefact of the evaluation flow?}\label{sec:exp-indep}
Warp error computed with the kind of flow the filter uses could reward the filter for agreeing with itself, and blurring lowers any warp
error. On 20 main-validation scenes (every third of the 60, hard level; our pipeline and the official Real-ESRGAN) we therefore measured
the warp error under RAFT flow on the ground truth, DISTS, and the ground-truth-relative temporal error
$\Et = \frac1T\sum_t \|(s_t-W s_{t-1})-(g_t-W g_{t-1})\|_1$ (mean absolute value in grey levels; $W$ warps along the ground-truth flow),
adding limited Lanczos-4, limited MacCormack and an exploratory adaptive BFECC (Fig.~\ref{fig:frontier}; all numbers in
Table~\ref{tab:indep}, App.~\ref{app:supp}). \INDEPTEXT

\para{Why keeping more texture is worse against the truth in time.} Under exact motion compensation, \eqref{eq:err} says that persistent
errors cancel in $\Et$, so all transports should tie at equal warp error. On real video every transport is slightly worse than bilinear
(at most 0.05 on about 5.5 grey levels) on 18--20 of 20 scenes for both generators. A sharper transport keeps more of the static term
$R\,b$, the persistent hallucination; on real video it is carried along an estimated flow and through occlusions and non-rigid motion,
whereas the truth moves with the scene, so it no longer cancels and enters $\Et$ in proportion to how much of it is kept. Across the six
transports and 20 scenes, the equal-warp excess of $\Et$ over bilinear correlates with the equal-warp drop of $\corrHF$ ($r=0.63$ for our
pipeline, $0.78$ for the official Real-ESRGAN; rank correlation of the transport means $0.83$ and $0.94$), but not with the LPIPS gain
($r=-0.13$ and $0.02$). The excess is thus not ``sharpness'' as such but kept texture that disagrees with the truth. OGWM has the
largest excess, more than its $\corrHF$ loss (equal to Lanczos-4's) explains; its position error adds a misregistration of its own.

\para{DGAF-VSR and cost.} Appended to DGAF-VSR~\cite{xu2025dgaf}, any pixel-level recursion trades its perceptual quality for
stability, so a model with strong temporal modelling should not be post-filtered; limited BFECC costs 2.4\,ms per 720p frame
(App.~\ref{app:supp}).

\section{Discussion and limitations}\label{sec:discussion}
\para{A lesson for temporal evaluation.} Frame-difference metrics reward a video for repeating itself, true or not; a filter makes a
generator's hallucination stable, and a better filter keeps more of it. Temporal quality in VSR should therefore be reported with a
measure of truth: the ground-truth-relative error $\Et$ in time and, per band, $\gamma$ or $\corrHF$ in space.
\para{Size of the effects.} The tiny $p$-values of Table~\ref{tab:val} say that the \emph{direction} is the same in almost every scene,
not that the difference is visible: the probe changes LPIPS by 0.005--0.009 and PSNR by about 0.06\,dB, and we ran no user study or
just-noticeable-difference test. Its role is to expose the mechanism.
\para{Scope and next steps.} We study per-frame generators followed by a post-hoc filter, on REDS with synthetic degradations and
generators of the Real-ESRGAN family; the main finding was measured after the data existed. Two extensions matter most. First,
diffusion VSR with temporal layers produces temporally coherent texture by construction; whether that texture is also stably wrong can
be answered with the same measurement, which needs only the ground truth and the output. Second, real-world video without ground truth
needs a proxy for $\gamma$, for example from multiple observations of the same surface.

\section{Conclusion}
Temporal filtering makes generated video stable, and frame-difference metrics reward the stability; but beyond the input's resolution
limit what is stabilised is largely hallucination. Two predictable mechanisms explain it: re-interpolation dissipates coherent texture,
true and invented alike, and averaging removes flicker at a rate set by its temporal correlation, so the persistent part of the
hallucination survives. In the band the degradations erase, no filter that sees only the video can tell invented texture from true
texture. Temporal quality in VSR should therefore be judged against the truth, not only against the previous frame.

{\small\bibliographystyle{ieeenat_fullname}\bibliography{main}}

\clearpage\appendix
\section{Experiments: status, identifiers and pre-registration}\label{app:ids}
\begin{table}[h]\centering\small\setlength{\tabcolsep}{3pt}
\resizebox{\linewidth}{!}{\begin{tabular}{lll}\toprule
experiment (paper) & status & code identifier\\\midrule
steady-state test & pre-registered & E6\\
correlated averaging & pre-registered; out of sample & E6b; E9\\
transport convergence & confirmatory & E7, E7b\\
benefit test & diagnostic & E8\\
pilot validation (30 scenes, 2 generators) & pre-registered & val5\\
main validation (60 scenes, 3 generators) & pre-registered & val6\\
independent-flow evaluation & diagnostic & indep\\
$\gamma$, $\pi$ measurement (Sec.~\ref{sec:gamma}) & diagnostic & beta\_real ($\beta=\gamma-1$)\\
DGAF-VSR comparison & diagnostic & compare\\
mechanism checks on synthetic data & exploratory & E1--E5\\\bottomrule
\end{tabular}}
\caption{Every experiment, its status and its identifier in the code release.}\label{tab:ids}
\end{table}
\para{Pre-registration.} The motivating pipeline was itself tested in four pre-registered validations (validations 1--4) before this
study; validations 1 and 4 each failed their main hypothesis, which is part of why we turned from building the pipeline to explaining
it. The pilot and main validations, the steady-state test and the correlated-averaging test each have a plan and a verdict script
written before the data, with SHA-256 hashes of plan, code and checkpoints recorded at that time. The plans and verdict scripts are in
the code release, each with its outcome; the hash files are archived by the authors. Two predictions of the steady-state test failed
(Sec.~\ref{sec:exp-theory}); all other registered hypotheses of these four held.
\para{Motivating pipeline, absolute numbers.} PSNR/LPIPS/warp error at mild degradation: 27.09/0.275/2.93 for our pipeline vs.\
26.13/0.330/4.10 for STAR with our best temporal adapter; tied on warp error at hard degradation, lost at an unseen one. The generator's
sub-pixel shift-equivariance error is 5.9 grey levels, its own warp error 6.1.

\section{Two transports in detail}\label{app:transports}
\begin{aproposition}[BFECC]\label{prop:bfecc}
With a symmetric kernel the backward interpolation has response $\overline{\Hr}$. BFECC, $T=W\bigl(I+(I-W'W)/2\bigr)$, therefore has
\begin{equation}
  \hat B = \Hr\cdot\frac{3-|\Hr|^2}{2}, \qquad |\hat B| = \bigl|f(|\Hr|)\bigr|,
\end{equation}
where $f(r)=r\,(3-r^2)/2$.
\begin{enumerate}
\item On $0\le r\le2$, $|f(r)|\le1$, with equality if and only if $r\in\{1,2\}$.
\item The amplitude error becomes second order: $f(1-\varepsilon) = 1-\frac32\,\varepsilon^2+\frac12\,\varepsilon^3$.
\item For $0<|\Hr|<\sqrt3$ the correction factor is real and positive, so BFECC keeps the phase of the underlying interpolator: it adds
  no dispersion but does not remove any. Beyond $\sqrt3$ the phase flips.
\end{enumerate}
These statements concern the linear scheme under uniform translation; the min--max limiter makes the scheme nonlinear.
\end{aproposition}

\begin{figure}[h]\centering\small
\fbox{\begin{minipage}{0.95\linewidth}\raggedright
\textbf{Algorithm 1} limited BFECC transport (bilinear $W$)\\[2pt]
\textbf{input} state $s$ in frame $t-1$; flows $f_{t\to t-1}$, $f_{t-1\to t}$\\
1:\ $\tilde s \leftarrow W(s, f_{t\to t-1})$ \hfill\emph{forward}\\
2:\ $\hat s \leftarrow W(\tilde s, f_{t-1\to t})$ \hfill\emph{back}\\
3:\ $o \leftarrow W\bigl(s+\tfrac12(s-\hat s),\ f_{t\to t-1}\bigr)$ \hfill\emph{compensate half}\\
4:\ $\ell \leftarrow W_{\mathrm{nn}}\bigl(\operatorname{erode}_{3\times3}(s), f_{t\to t-1}\bigr)$ \hfill\emph{local min}\\
5:\ $h \leftarrow W_{\mathrm{nn}}\bigl(\operatorname{dilate}_{3\times3}(s), f_{t\to t-1}\bigr)$ \hfill\emph{local max}\\
6:\ \textbf{return} $\min\bigl(\max(o,\ell),\,h\bigr)$ \hfill\emph{limiter}
\end{minipage}}
\end{figure}

\begin{aproposition}[upsampled-grid warp of DGAF-VSR]\label{prop:ogwm}
Nearest $\times4$ up-sampling, bilinear warp and nearest $\times1/4$ down-sampling, with correct coordinates and fractional shift
$r\in[0,1)$, equal the two-tap transport with weight
\begin{align}
  \lambda_c(r) &= \operatorname{clip}(4r-1.5,\ 0,\ 1), \label{eq:lamc}\\
  \lambda_t(r) &= \min(1,\ 4r), \label{eq:lamt}
\end{align}
for down-sampling at block centres and at the top-left sub-pixel (the released code), respectively. The centred version never
dissipates more than bilinear, $\lambda_c(1-\lambda_c)\le r(1-r)$, but has a position error $|\lambda_c-r|\le 0.375$; the top-left version
can dissipate more (e.g.\ at $r=0.125$).
\end{aproposition}
OGWM thus trades dissipation for dispersion, a reasonable choice for a single warp that feeds a trained network. Inside a recursion,
Prop.~\ref{prop:steady} turns the dispersion back into dissipation. The released \texttt{flow\_warp} also samples at $xW/(W-1)-0.5$ on its
grid; unit tests (ramp, impulse, checkerboard, integer and sub-pixel shifts) confirm this---under zero flow an impulse is split
$0.76/0.16$ and a checkerboard keeps 44\% of its amplitude---and we do not transplant it.

\begin{figure}[h]\centering
\includegraphics[width=\linewidth]{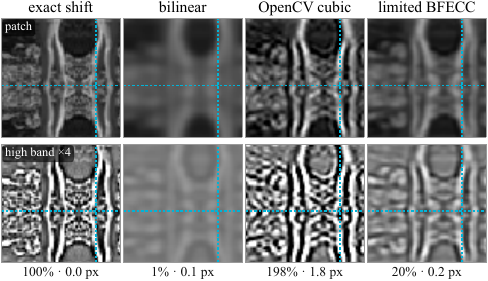}
\caption{Repeated warping blurs, amplifies or displaces texture. A ground-truth texture patch moved by $(0.30,0.15)$\,px per step for
32 steps by pure transport (periodic grid). Below each column: high-band energy relative to the exact shift, and the remaining
displacement; the dashed lines mark strong edges of the exact shift, against which the displacement of OpenCV's cubic is
visible.}\label{fig:transport}
\end{figure}

\begin{aproposition}[moments and consistency, continued]\label{prop:momentsB}
In the setting of Prop.~\ref{prop:moments}:
\begin{enumerate}
\item The minimal correction $w_k+c_0+c_1 k$, with $(c_0,c_1)$ solving a $2\times2$ linear system, restores both conditions.
\item For $A\le0$, $\sum_k|w_k| = 1-2A\,\delta(1-\delta) \le 1-A/2$, which is $1.375$ for OpenCV; at $\delta=0.5$ and period 8 the
  cubic transport amplifies ($q>1$).
\end{enumerate}
\end{aproposition}
Figure~\ref{fig:transport} shows the blur and the drift on a real texture: after 32 steps of pure transport, bilinear keeps 1\% of the
high-band energy, OpenCV's cubic amplifies it to 198\% and displaces the content by 1.8\,px (Eq.~\eqref{eq:keysbias} predicts about
2\,px), Lanczos-4 (not shown) keeps 88\% but displaces it by 0.8\,px, and limited BFECC keeps 20\% with almost no displacement. The
limiter keeps limited BFECC within the range of its input for any flow; error contraction of the recursion with limited BFECC is
guaranteed only for $a<0.5$.

\section{What is formally verified}\label{app:formal}
Every lemma, proposition and theorem of Sec.~\ref{sec:theory} and App.~\ref{app:transports} is proved in Lean~4 with Mathlib, together
with the supporting algebra (103 theorems; each depends only on Lean's standard axioms, and no proof is left open). This includes
Theorem~\ref{thm:limit} for any finite observation space and its noiseless case, the remarks inside Prop.~\ref{prop:benefit} (the
bracket equals $\Re\langle b,g+b\rangle$; $\Lambda<0$ requires $0<\gamma<1$; the $(1-h\rho)\sigma^2$ variant), and the identity behind
\eqref{eq:gamma}: if $x=\gamma g+b_\perp$ with $b_\perp\perp g$ over a band, the regression returns $\gamma$. Three modelling steps are
assumed rather than formalised: that a translation-invariant operator on a periodic grid is diagonal in the Fourier basis; that the
stationary second moments of the processes satisfy the linear recursions used in Prop.~\ref{prop:incoh} and \eqref{eq:Etime}; and that
OpenCV implements the kernels analysed, which we verify numerically. The Gaussian evaluation $\dTV\le\varepsilon/(\sigma\sqrt{2\pi})$
after Theorem~\ref{thm:limit}, and the fact that quantisation cannot increase the total variation distance, are standard results that
we cite rather than formalise. The experimental code is not formally verified.

\section{Supplementary results}\label{app:supp}
\begin{figure*}[h]\centering
\includegraphics[width=\linewidth]{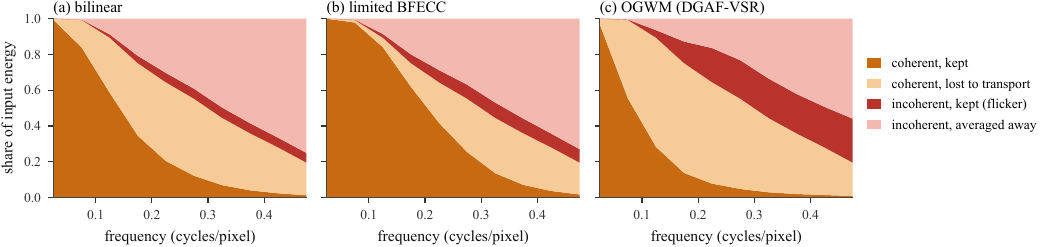}
\caption{Where the texture goes: share of the generator's energy per band that is kept or lost at $a=0.8$, split into coherent and
incoherent parts (controlled sequence, official Real-ESRGAN). Bilinear loses coherent texture to transport, limited BFECC keeps it, and
OGWM keeps the least coherent texture and the most flicker.}\label{fig:budget}
\end{figure*}
\begin{figure*}[h]\centering
\includegraphics[width=\linewidth]{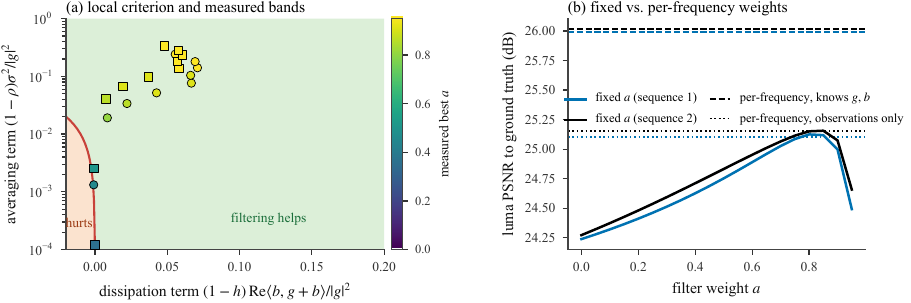}
\caption{Benefit test. (a)~Sign of the local criterion \eqref{eq:benefit}; markers are the ten frequency bands of the two controlled
sequences, coloured by the measured best weight: low bands sit near the boundary and want little filtering, high bands want a lot.
(b)~Luma PSNR to the ground truth for fixed weights and for per-frequency weights chosen with knowledge of $g,b$ (dashed) or from
observations only (dotted).}\label{fig:phase}
\end{figure*}
\para{More on the controlled tests.} \OOSMORE{} Catmull--Rom ($A=-0.5$) converges at order 2, and the moment-corrected cubic and
Lanczos kernels converge at order 1, although they still amplify slightly ($q$ up to 1.03); the first-moment defect reaches 0.048\,px
per step for Keys with $A=-0.75$ and 0.015\,px for normalised Lanczos-4.
\newcommand{\w}[1]{{\color{gray}\scriptsize(#1)}}
\begin{table*}[t]\centering\small\setlength{\tabcolsep}{4pt}
\resizebox{\textwidth}{!}{\begin{tabular}{l|ccccc|ccc}\toprule
 & \multicolumn{5}{c|}{our pipeline (20 scenes)} & \multicolumn{3}{c}{official Real-ESRGAN (20 scenes)}\\
transport vs.\ bilinear & $\Delta$LPIPS$\downarrow$ & $\Delta$DISTS$\downarrow$ & $\Delta$PSNR$\uparrow$ & $\Delta\Et\downarrow$ & $\Delta\corrHF\uparrow$ & $\Delta$LPIPS$\downarrow$ & $\Delta$PSNR$\uparrow$ & $\Delta\Et\downarrow$\\\midrule
limited BFECC & $\mathbf{-0.0055}$\,\w{20} & $\mathbf{-0.0040}$\,\w{20} & $-$0.075\,\w{0} & +0.020\,\w{0} & $-$0.0050\,\w{0} & $\mathbf{-0.0037}$\,\w{20} & $-$0.044\,\w{0} & +0.013\,\w{0}\\
limited MacCormack & +0.0018\,\w{1} & +0.0009\,\w{5} & $-$0.037\,\w{1} & +0.015\,\w{0} & $-$0.0017\,\w{1} & +0.0002\,\w{8} & $-$0.010\,\w{5} & +0.006\,\w{2}\\
Lanczos-4 & $\mathbf{-0.0087}$\,\w{20} & $\mathbf{-0.0042}$\,\w{20} & $-$0.117\,\w{0} & +0.030\,\w{0} & $-$0.0082\,\w{0} & $\mathbf{-0.0026}$\,\w{19} & $-$0.080\,\w{0} & +0.019\,\w{0}\\
limited Lanczos-4 & $\mathbf{-0.0089}$\,\w{20} & $\mathbf{-0.0041}$\,\w{20} & $-$0.113\,\w{0} & +0.030\,\w{0} & $-$0.0079\,\w{0} & $\mathbf{-0.0029}$\,\w{19} & $-$0.073\,\w{0} & +0.018\,\w{0}\\
OGWM (DGAF-VSR) & $\mathbf{-0.0032}$\,\w{19} & $-$0.0010\,\w{16} & $-$0.118\,\w{0} & +0.049\,\w{0} & $-$0.0079\,\w{0} & $\mathbf{-0.0020}$\,\w{19} & $-$0.067\,\w{0} & +0.024\,\w{0}\\
adaptive BFECC & $\mathbf{-0.0057}$\,\w{20} & $\mathbf{-0.0037}$\,\w{20} & $-$0.064\,\w{0} & +0.016\,\w{0} & $-$0.0044\,\w{0} & $\mathbf{-0.0029}$\,\w{20} & $-$0.033\,\w{0} & +0.009\,\w{0}\\
\bottomrule\end{tabular}}
\caption{Keeping more texture buys perceptual scores and costs truth, also under a flow the filter never sees. Post-hoc evaluation on
20 main-validation scenes (hard): mean difference to bilinear at equal warp error measured with RAFT flow on the ground truth
($a\in\{0.2,\dots,0.9\}$ frontiers). Grey: number of scenes (of 20) where the transport is better than bilinear; bold: better in at
least 18. PSNR in dB; $\Et$ in grey levels (0--255); $\corrHF$: correlation with the ground-truth high band.}\label{tab:indep}
\end{table*}

\para{More on the independent-flow evaluation.} \INDEPMORE
\para{DGAF-VSR.} A system-level ranking would be unfair in both directions: DGAF-VSR~\cite{xu2025dgaf} is trained on REDS train, which
contains our main-validation scenes, and for bicubic input only. On the main-validation inputs (60 scenes, four generator/level groups),
limited BFECC outperforms the isolated OGWM operator at equal warp on LPIPS (48--60/60 scenes), PSNR (50--60/60) and $\corrHF$
(42--60/60); OGWM's PSNR cost is 1.2--2.5$\times$ that of BFECC, as Prop.~\ref{prop:ogwm} predicts. This says nothing about OGWM inside
DGAF-VSR's trained network. On REDS4 (official bicubic $\times4$, 400 frames at 720p) with the released weights (seed 42, 50 steps, PyTorch
SDPA instead of xformers) we reproduce the reported RGB PSNR 28.17 and LPIPS 0.095 exactly, per clip. Among recursions on its output,
limited BFECC is best (LPIPS lower than bilinear on 4/4 clips at equal warp for 0.03\,dB), but at $a=0.4$ the warp error drops from 5.00 to
3.20 grey levels and PSNR rises by 0.7\,dB, while LPIPS rises from 0.095 to 0.114 and tLPIPS and tOF worsen.
\para{Cost.} On one RTX~A6000, per 720p frame, limited BFECC takes 2.4\,ms on the GPU (76\,MiB, about 0.1\,GFLOPs; bilinear 0.36\,ms; the
released OGWM, which warps the full $4\times$ grid, 3.3\,ms and 450\,MiB), the Real-ESRGAN generator 175\,ms (2.1\,TFLOPs), the EDVR
restorer 324\,ms (5.0\,TFLOPs), and DGAF-VSR about 292\,TFLOPs, 17--22\,s and 12.9\,GiB. DIS flow in both directions with the occlusion
check, timed separately on a 16-thread desktop CPU, takes 113\,ms.
\begin{figure*}[h]\centering
\includegraphics[width=\linewidth]{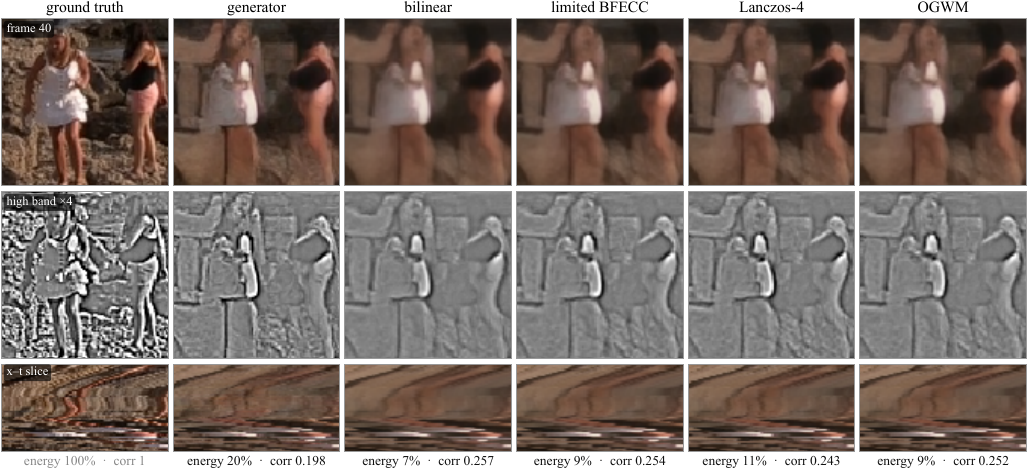}
\caption{A typical main-validation scene (120), rows and numbers as in Fig.~\ref{fig:qual}: bilinear keeps 7\% of the true high-band
energy, the sharper transports 9--11\%, and their correlation with the true high band is no higher (0.243--0.254 vs.\
0.257).}\label{fig:qual2}
\end{figure*}
\para{Limiter boundary.} The limiter's morphology in our locked code ignores periodic wrap-around; this affects only periodic synthetic
experiments with long pure transport (transport convergence), and rerunning the steady-state test with a boundary-consistent limiter
leaves the reported deviations unchanged.
\end{document}